\pdfoutput=1
\documentclass[letterpaper]{article}
\usepackage{aaai2026}
\copyrighttext{Accepted at the AAAI 2027 Workshop on Geometric and Spatial Reasoning in Vision-Language Models (GSR-VLM).}
\usepackage{times}
\usepackage{helvet}
\usepackage{courier}
\usepackage[hyphens]{url}
\usepackage{graphicx}
\usepackage{natbib}
\usepackage{caption}
\usepackage{amsmath}
\usepackage{amssymb}
\usepackage{amsthm}
\usepackage{mathtools}
\usepackage{booktabs}
\usepackage{multirow}

\newtheorem{proposition}{Proposition}
\newtheorem{observation}{Observation}
\theoremstyle{definition}
\newtheorem{definition}{Definition}
\theoremstyle{remark}

\newcommand{\pdrope}{PD-RoPE}
\newcommand{\pdropelta}{PD-RoPE-LTA}
\newcommand{\pdropeplus}{PD-RoPE+}
\newcommand{\mrope}{M-RoPE}
\newcommand{\mropeint}{M-RoPE-Interleaved}
\newcommand{\mropei}{MRoPE-I}
\newcommand{\videorope}{VideoRoPE}
\newcommand{\hope}{HoPE}
\newcommand{\circlerope}{Circle-RoPE}
\newcommand{\pureoned}{Pure-1D}
\newcommand{\vanillaoned}{Vanilla-1D}
\newcommand{\R}{\mathbb{R}}
\newcommand{\Z}{\mathbb{Z}}

\title{Pair-Decoupled Rotary Position Embeddings: Resolving Cross-Image Phase Collisions and 2D Collapse in Vision-Language Models}
\author{Rishabh Patil}
\affiliations{
    Independent Researcher\\
    rishabhpatil@gmail.com
}

\begin{document}

\maketitle

\begin{abstract}
Multimodal Rotary Position Embeddings assign one static coordinate vector to each token before self-attention. On integer patch grids, this per-token map cannot jointly preserve shift-invariant planar intra-image offsets, prevent cross-image spatial phase collisions, and keep sequence position growth independent of image resolution. Resetting spatial coordinates per image (\mropei{} and \hope{}) induces strong cross-image attention collisions at matching patch locations, whereas flattening intra-image grids (\pureoned{}, \circlerope{}, and \vanillaoned{}) degrades gridline-free matrix lookup on pretrained Vision-Language Models by over $60$ percentage points. We introduce Span-Scoped Pair-Decoupled RoPE (\pdrope{}), a block-structured per-pair rotary operator applying spatial-temporal offsets within each visual span and scalar entity timestamps advancing by $+1$ per image across spans and text. Under atomic visual prefill, \pdrope{} preserves exact $1\times$ KV-cache memory and zero decode overhead, while our single-pass fused Triton kernel beats compiled FlexAttention on multi-image prefill and runs within $6\%$ to $14\%$ of FlashAttention-2 on $8{:}1$ grouped-query attention. Across multi-seed pure-text LLM grafts, \pdropelta{} and \pdropeplus{} match \videorope{} and \mropeint{} inside the trained window at $14\times$ cursor compression and outperform unscaled baselines once rotary positions overflow the trained horizon.
\end{abstract}

\section{Introduction}
\label{sec:intro}

Autoregressive Vision-Language Models (VLMs) interleave 1D text tokens with 2D image patch grids and 3D video clips inside one causal Transformer decoder \cite{wang2024qwen2vl,bai2025qwen25vl,bai2025qwen3vl}. Because Rotary Position Embeddings (RoPE) \cite{su2024roformer,barbero2025round} encode relative displacement through planar rotations $\langle \mathbf{R}(\mathbf{p}_i)\mathbf{q}_i,\, \mathbf{R}(\mathbf{p}_j)\mathbf{k}_j\rangle$, multimodal extensions map each token $i$ to a 3-axis coordinate $\mathbf{p}_i = (T_i, H_i, W_i) \in \R^3$ across temporal ($T$), vertical ($H$), and horizontal ($W$) rotary subspaces.

Recent designs vary how frequencies and coordinates are assigned, including contiguous \mrope{} \cite{wang2024qwen2vl,bai2025qwen25vl}, interleaved \mropeint{} \cite{bai2025qwen3vl}, spatial-reset \mropei{} \cite{huang2026mropei}, zero-temporal-frequency \hope{} \cite{li2025hope}, diagonal-stride \videorope{} \cite{wei2025videorope}, cone-projected \circlerope{} \cite{wang2025circlerope}, and fractional-stride V2PE \cite{ge2024v2pe}. Despite their differences, all of these methods share one structural assumption: \emph{every token receives one static coordinate vector $\mathbf{p}_i$ prior to attention}. Rotating $\mathbf{q}_i$ and $\mathbf{k}_j$ once forces the same coordinate vector to serve three distinct attention regimes simultaneously:
\begin{enumerate}
  \item \textbf{Intra-span spatial perception ($\text{Patch} \leftrightarrow \text{Patch}$ within span $m$):} Heads require orthogonal 2D offsets $(r_i - r_j,\, c_i - c_j)$ on high-frequency channels to resolve row-column alignment, dense OCR, tables, and bounding boxes.
  \item \textbf{Cross-span disambiguation ($\text{Span } m \leftrightarrow \text{Span } n$, $m \neq n$):} Carrying $(r, c)$ into cross-image inner products creates phase collisions ($\Delta H = \Delta W = 0$) at matching patch coordinates across distinct images.
  \item \textbf{Long-horizon compactness ($\text{Text} \leftrightarrow \text{Span } m$ and multi-image streams):} Avoiding cross-image collisions via diagonal cursor jumps ($\Delta s = \max(H_m, W_m)$ in \mrope{} and \videorope{}) or flat token indexing ($\Delta s = H_m W_m$ in \vanillaoned{}) inflates rotary positions by $14$ to $30\times$ or $196$ to $441\times$ per image, exhausting the trained position horizon on multi-image and interleaved-document streams.
\end{enumerate}

\begin{figure*}[t]
  \centering
  \includegraphics[width=\textwidth]{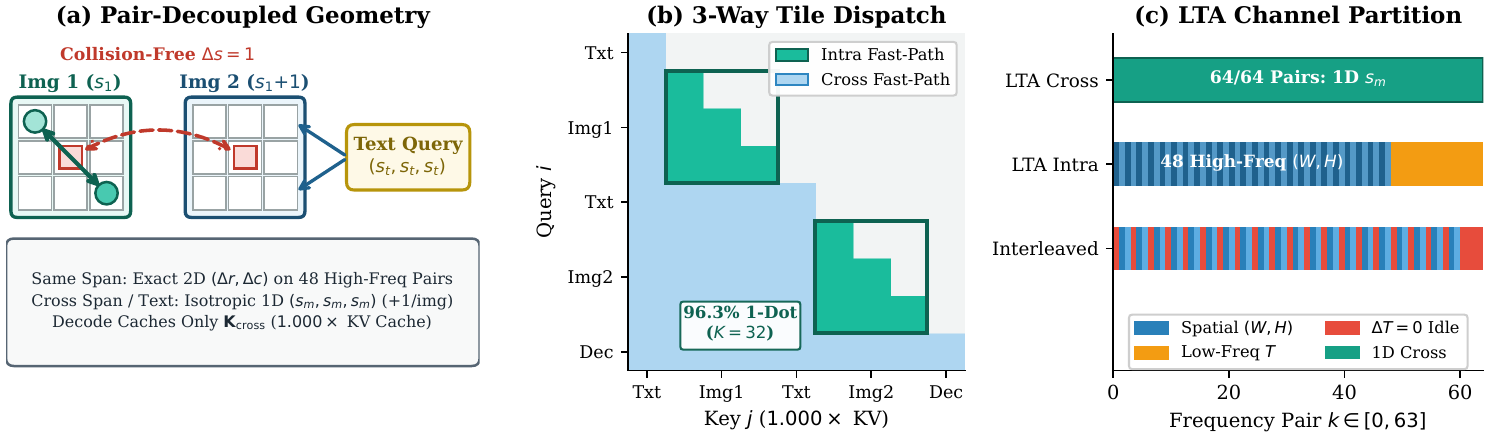}
  \caption{\textbf{Overview of Span-Scoped \pdrope{}, \pdropelta{}, and \pdropeplus{}.} \textbf{(a)} Decoupling intra-span 2D coordinates from isotropic cross-entity 1D timestamps preserves $(\Delta r, \Delta c)$ offsets inside each image while removing cross-image $\Delta H = \Delta W = 0$ phase collisions. \textbf{(b)} Our single-pass fused Triton FlashAttention-2 kernel dispatches pure intra-span and pure cross-entity tiles to single-dot fast paths ($96.3\%$ of causal tiles at $K=32$) while caching only $\mathbf{K}_{\mathrm{cross}}$ ($1.000\times$ KV cache, zero decode overhead). \textbf{(c)} \pdropelta{} allocates all $48$ high- and mid-frequency pairs to $(W, H)$ intra-span while collapsing all $64/64$ pairs into 1D entity timestamps $s_m$ cross-span, paired with orthonormal per-span tags $\boldsymbol{\tau}_m$ (\pdropeplus{}).}
  \label{fig:schematic}
\end{figure*}

We formalize this conflict (Proposition~\ref{prop:trilemma}) and resolve it by making the rotary coordinate \textbf{block-structured per token pair} (Figure~\ref{fig:schematic}, Section~\ref{sec:method}), following the broader lineage of pair-indexed relative biases in T5 \cite{raffel2020t5}, ALiBi \cite{press2022alibi}, and segment-masked document packing. Under \textbf{Span-Scoped Pair-Decoupled RoPE (\pdrope{})}, token pairs inside the same visual span ($\mathrm{span}(i) = \mathrm{span}(j) \ge 1$) interact under 2D or 3D spatial-temporal offsets, whereas cross-span and text-to-vision pairs interact under isotropic 1D entity timestamps advancing by $+1$ per image.

Pair-dependent coordinates do not require $\mathcal{O}(L^2)$ attention matrices or a $2\times$ KV cache. Observation~\ref{obs:kv_exact} shows that under atomic span prefill, decoded text tokens ($\mathrm{span}(q) = 0$) and subsequent multi-turn visual spans never query cached visual keys on the intra-span branch; storing only $(\mathbf{K}_{\mathrm{cross}}, \mathbf{V})$ plus $12$~bytes of scalar metadata yields \textbf{exact $1.000\times$ KV-cache memory and zero decode overhead}. We pair this geometry with Low-frequency Temporal Allocation in \textbf{\pdropelta{}} (zero extra parameters, dedicating all $48/64$ highest-frequency pairs to 2D intra-span perception while collapsing all $64/64$ cross-span pairs to 1D timestamps) and \textbf{\pdropeplus{}} (a $+0.56\text{M}$-parameter zero-initialized orthonormal per-span instance tag trained with random index offsets).

Our contributions are three-fold:
\begin{enumerate}
  \item \textbf{Geometric Diagnosis of Multimodal RoPE Failures:} We formalize the single-vector horizon-collision trade-off and show mechanistically why spatial-reset designs (\mropei{} on $40/64$ pairs and \hope{} across all $64/64$ pairs) induce cross-image attention collisions, while flat-1D designs (\pureoned{}, \circlerope{}, \vanillaoned{}) sacrifice either 2D matrix lookup or position-horizon capacity.
  \item \textbf{Pair-Decoupled Geometry at $1.000\times$ KV Cache:} We introduce \pdropelta{} and \pdropeplus{}, establish exact $1.000\times$ multi-turn KV-cache parity, and implement a single-pass fused Triton kernel that outperforms two-pass PyTorch and compiled \texttt{FlexAttention} baselines on multi-image prefill while staying within $6.3\%$ to $14.0\%$ of native FlashAttention-2 multi-image prefill on $8{:}1$ GQA.
  \item \textbf{Controlled 3-Seed Grafting and Binding-Horizon Evaluation:} Across zero-shot surgery on 7B and 8B VLMs, 3-seed pure-text LLM grafts (including \vanillaoned{} and \hope{}), and a binding position-horizon benchmark up to $K=128$ images ($57{,}700$ tokens), \pdropelta{} and \pdropeplus{} match \videorope{} and \mropeint{} within the trained horizon while maintaining accuracy once unscaled baseline rotary positions exceed the training window.
\end{enumerate}

\section{Related Work}
\label{sec:related}

\paragraph{1D and 2D Rotary Position Embeddings.}
RoFormer \cite{su2024roformer} encodes relative token offsets $\mathbf{p}_i - \mathbf{p}_j$ via multiplicative $2\times 2$ planar rotations. In language models, \citet{barbero2025round} show that high-frequency rotary channels form sharp local positional heads while low-frequency channels track long-range context. Vision encoders extend RoPE to 2D patch grids via axial splitting in RoPE-ViT \cite{heo2024ropevit} and Pixtral's RoPE-2D \cite{agrawal2024pixtral}, or learned Lie-algebraic generators in LieRE \cite{ostmeier2025liere}.

\paragraph{Multimodal 3D RoPE Variants.}
Qwen2-VL \cite{wang2024qwen2vl} and Qwen2.5-VL \cite{bai2025qwen25vl} partition rotary pairs contiguously into $[16T, 24H, 24W]$ (\mrope{}) and advance the cursor by $\max(H_m, W_m)$ per image; Qwen2.5-Omni \cite{xu2025qwen25omni} aligns audio-video clocks via TMRoPE, and Qwen3-VL \cite{bai2025qwen3vl} interleaves $[24T, 20H, 20W]$ channels (\mropeint{}). \videorope{} \cite{wei2025videorope} moves $T$ to the $16$ lowest frequencies to prevent temporal wrapping while retaining $\max(H_m, W_m)$ diagonal jumps. To compress position IDs, \mropei{} \cite{huang2026mropei} resets $(H, W) \to (0, 0)$ per image with $+1$ temporal steps, and \hope{} \cite{li2025hope} combines high-frequency spatial allocation with zero-frequency temporal transport ($\omega_t = 0$) and dynamic temporal scaling. Conversely, \circlerope{} \cite{wang2025circlerope} maps patches onto an orthogonal cone for uniform text-to-patch distance, and V2PE \cite{ge2024v2pe} flattens patches with fractional strides. Section~\ref{sec:method} shows that every single-vector choice breaks at least one geometric invariant.

\paragraph{Pairwise Biases and Programmable Attention.}
Pair-dependent positional structure has clear precedent in additive relative biases such as T5 \cite{raffel2020t5} and ALiBi \cite{press2022alibi}. In FlashAttention-2/3 \cite{dao2024flashattention2,shah2024flashattention3} and Ring Attention \cite{liu2024ring}, online log-sum-exp ($\mathrm{LSE}$) rescaling computes exact attention in $\mathcal{O}(L)$ memory. While PyTorch \texttt{FlexAttention} \cite{dong2024flexattention} compiles scalar post-dot \texttt{score\_mod} transformations, it cannot switch between two vector inner products within a single pass at head dimension $D$, motivating both our two-pass block-sparse \texttt{FlexAttention} baseline and our single-pass fused Triton kernel.

\section{Pair-Decoupled Rotary Geometry}
\label{sec:method}

Consider a causal sequence of length $L$ containing text tokens ($\mathrm{span}(i) = 0$), optional padding ($\mathrm{span}(i) = -1$), and $K$ visual spans $\{S_m\}_{m=1}^K$ ($\mathrm{span}(i) = m \ge 1$). Image span $S_m$ has merged grid $(H_m, W_m)$ of $N_m = H_m W_m$ tokens indexed by $(r_i, c_i) \in \{0, \dots, H_m-1\} \times \{0, \dots, W_m-1\}$; video span $S_v$ has $T_v$ frames of grid $(H_v, W_v)$ (with any interleaved text timestamp tokens assigned $\mathrm{span} = 0$). Let head dimension $D = 2d$ have inverse frequencies $\omega_k = \theta^{-2k/D}$ ($k \in \{0, \dots, d-1\}$) partitioned into nonempty sets $\mathcal{I}_T \sqcup \mathcal{I}_H \sqcup \mathcal{I}_W$ with $|\mathcal{I}_H|, |\mathcal{I}_W| \ge 1$.

\subsection{The Single-Vector Horizon-Collision Trade-Off}

\begin{definition}[Single-Vector 3-Axis RoPE]
\label{def:single_vec}
A causal single-vector assignment maps each non-padding token $i$ to one integer coordinate $\mathbf{p}_i = (T_i, H_i, W_i) \in \Z_{\ge 0}^3$ before attention, where text token $t$ carries an isotropic cursor $\mathbf{p}_t = (s_t, s_t, s_t)$ satisfying $s_t > \max_{j < t}\max(T_j, H_j, W_j)$.
\end{definition}

\begin{proposition}[Horizon-Collision Trade-Off]
\label{prop:trilemma}
Over $K \ge 2$ images of grid size $H \times W$ ($H, W \ge 2$), no single-vector assignment (Definition~\ref{def:single_vec}) can jointly satisfy: (i) \emph{shift-invariant 2D intra-image offsets} $\mathbf{p}_{m,r_1,c_1} - \mathbf{p}_{m,r_2,c_2} = (0, \alpha(r_1 - r_2), \beta(c_1 - c_2))$ with $\alpha, \beta \in \Z \setminus \{0\}$; (ii) \emph{cross-image spatial collision-freeness} $(H_{m,r_1,c_1}, W_{m,r_1,c_1}) \neq (H_{n,r_2,c_2}, W_{n,r_2,c_2})$ for $m \neq n$; and (iii) \emph{$\mathcal{O}(1)$ per-image horizon growth} $s_{\mathrm{text}} \le C K$ for $C$ independent of $(H, W)$. Any assignment satisfying (i) and (ii) requires $s_{\mathrm{text}} \ge \lceil\sqrt{K H W}\rceil$, and $s_{\mathrm{text}} \ge K\max(H, W)$ under unit-stride diagonal jumps.
\end{proposition}

\begin{proof}[Proof sketch]
Properties (i) and (ii) map all $K H W$ patches across $S_1, \dots, S_K$ to pairwise distinct lattice points in $\{0, \dots, s_{\mathrm{text}} - 1\}^2$, so $s_{\mathrm{text}}^2 \ge K H W$ by the pigeonhole principle, contradicting $s_{\mathrm{text}} \le C K$ as $H, W$ grow. Stride-aligned bounds ($\Omega(K\min(H, W) + \max(H, W))$) and text-to-patch corner asymmetry ($H_t - H_{m,r,c}$ varying with $r$) are proved in Appendix~\ref{app:proofs}.
\end{proof}

\paragraph{Why \mropei{} and \hope{} Collide Across Images.}
Proposition~\ref{prop:trilemma} explains the empirical failure modes of compact single-vector schemes at $D=128$ ($d=64$ pairs). \mropei{} \cite{huang2026mropei} resets $(H, W) \to (0, 0)$ on every image while advancing $T$ by $+1$; across distinct images $m \neq n$, patches at identical coordinates $(r, c)$ satisfy $\Delta H = \Delta W = 0$, forcing $40/64$ ($62.5\%$) of rotary pairs into zero-phase identity. \hope{} \cite{li2025hope} goes further by setting temporal frequencies to zero ($\omega_k = 0$ for $k \in \mathcal{I}_T$) to achieve scale-invariant temporal transport while also resetting spatial origins per image; consequently, between patch $(r, c)$ in image $m$ and patch $(r, c)$ in image $n$, $\Delta \phi_k = 0$ on \emph{all $64/64$ rotary pairs}, reducing the cross-image rotary transport matrix to the exact identity $\mathbf{I}_{128}$. Conversely, \pureoned{} and \circlerope{} \cite{wang2025circlerope} break Property~(i), while \vanillaoned{} breaks both Property~(i) and Property~(iii) ($\Delta s = H W$ per image).

\subsection{Span-Scoped \pdrope{}, \pdropelta{}, and \pdropeplus{}}

We lift RoPE from a per-token vector to a block-structured per-pair map by defining cross-entity coordinates $\mathbf{p}^{\mathrm{cross}}_i$ and intra-span coordinates $\mathbf{p}^{\mathrm{intra}}_i$:
\begin{align}
  \mathbf{p}^{\mathrm{cross}}_{i} &= (u_i,\, u_i,\, u_i), \label{eq:pcross} \\
  \mathbf{p}^{\mathrm{intra}}_{i} &= (u_i,\; s_{m,0} + r_i,\; s_{m,0} + c_i), \quad \mathrm{span}(i) = m \ge 1, \label{eq:pintra}
\end{align}
where $u_i = s_i$ on text tokens ($m_i = \mathrm{span}(i) = 0$), $u_i = s_{m,0} = s_m$ with cursor increment $\Delta s_m = 1$ on static images ($14$ to $30\times$ smaller than $\max(H_m, W_m)$ at $448$ to $840\text{ px}$, and $196$ to $441\times$ smaller than \vanillaoned{}), and $u_i = s_{v,\mathrm{start}} + t'_i$ with fixed spatial anchor $s_{v,0} = s_{v,\mathrm{start}}$ across frames of video clip $S_v$ (preventing timestamp-induced spatial drift across split video frames). Causal attention logits ($j \le i$ valid) select the intra-span inner product only when $m_i = m_j \ge 1$:
{\small
\begin{equation}
  S_{i,j} = \frac{1}{\sqrt{D}}\left\{\begin{array}{@{}l@{\;}l@{}}
    \langle \mathbf{R}(\mathbf{p}^{\mathrm{intra}}_i)\mathbf{q}_i, \mathbf{R}(\mathbf{p}^{\mathrm{intra}}_j)\mathbf{k}_j \rangle, & m_i{=}m_j{\ge}1, \\
    \langle \mathbf{R}(\mathbf{p}^{\mathrm{cross}}_i)\mathbf{q}_i, \mathbf{R}(\mathbf{p}^{\mathrm{cross}}_j)\mathbf{k}_j \rangle, & \text{otherwise.}
  \end{array}\right.
  \label{eq:pd_logit}
\end{equation}
}

\begin{observation}[Multi-Turn $1.000\times$ KV-Cache Exactness]
\label{obs:kv_exact}
Under atomic span prefill, caching only $(\mathbf{K}_{\mathrm{cross}}, \mathbf{V})$ with $\mathbf{K}_{\mathrm{cross}}[j] = \mathbf{R}(\mathbf{p}^{\mathrm{cross}}_j)\mathbf{k}_j$ plus two per-sequence scalars ($8$-byte cursor delta and $4$-byte max seen span ID $M_{\mathrm{past}}$) reproduces full-sequence attention~\eqref{eq:pd_logit} identically across all text decode steps ($\mathrm{span}(q) = 0$) and subsequent multi-turn visual prefills ($\mathrm{span}(i) \ge M_{\mathrm{past}} + 1 > \mathrm{span}(j)$ for all $j < L_{\mathrm{past}}$), requiring $1.000\times$ KV-cache memory and zero decode overhead.
\end{observation}

\paragraph{\pdropelta{} (Zero Extra Parameters).}
In \mropeint{} ($[24T, 20H, 20W]$), $24/64$ rotary pairs encode $T$ and contribute zero phase ($\Delta T = 0$) inside static images, idling every third high-frequency pair. \textbf{\pdropelta{}} assigns the $48$ highest-frequency pairs $k \in \{0, \dots, 47\}$ to interleaved $(W, H)$ and only the $16$ lowest-frequency pairs $k \in \{48, \dots, 63\}$ to $T$. Unlike \hope{} (which zeroes $\omega_k$ on $T$), \pdropelta{} retains non-zero $\omega_k = \theta^{-2k/D}$ across all $64$ pairs: intra-image pairs gain $+20\%$ active high-frequency 2D channels ($48$ vs.\ $40$), while isotropic cross-entity positions $(u_i, u_i, u_i)$ collapse \emph{all $64/64$ pairs} into standard 1D RoPE $\Delta \phi_k = (u_i - u_j)\omega_k$ (Appendix~\ref{app:proofs}).

\paragraph{\pdropeplus{} (Orthonormal Span Instance Tags).}
Even when cross-image rotary collisions are removed, shared ViT 2D position embeddings \cite{tschannen2025siglip2} create residual content-space similarity at matching coordinates across images. \textbf{\pdropeplus{}} adds a zero-initialized per-span vector $\boldsymbol{\tau}_m = \mathbf{W}_{\mathrm{out}}\,\mathrm{SiLU}(\mathbf{W}_{\mathrm{in}}\mathbf{q}_{\psi(m)} + \mathbf{b}_{\mathrm{in}})$ to visual embeddings at the LLM input, where $\{\mathbf{q}_r\}_{r=1}^{M}$ ($M=128$) is a fixed QR-orthonormal basis, $\mathbf{W}_{\mathrm{out}}$ is zero-initialized ($+0.56\text{M}$ parameters at $d_{\mathrm{model}}=2048$), and $\psi(m) = ((m - 1 + \delta_{\mathrm{off}}) \bmod M) + 1$ draws a random offset $\delta_{\mathrm{off}} \sim \mathrm{Uniform}\{0, \dots, M-1\}$ per training sequence ($\delta_{\mathrm{off}} = 0$ at evaluation) so all $M$ basis slots are trained uniformly even when training batches contain at most $6$ images.

\paragraph{Systems Realization.}
Because the intra-span indicator $\mathbf{M}_{ij} = \mathbb{I}[\mathrm{span}(i) = \mathrm{span}(j) \ge 1]$ over $K$ spans has matrix rank $K$, single-pass \texttt{FlexAttention} \texttt{score\_mod} \cite{dong2024flexattention} cannot express~\eqref{eq:pd_logit} at head dimension $D$ (Appendix~\ref{app:triton}), requiring two block-sparse \texttt{FlexAttention} passes merged via $\mathrm{LSE}$. Our single-pass fused Triton FlashAttention-2 forward and GQA-accumulated SRAM backward kernel classifies causal tiles via scalar min/max span reductions so that $96.3\%$ of causal tiles at $K=32$ execute a single dot product, accelerating multi-image prefill by up to $1.93\times$ over two-pass compiled \texttt{FlexAttention} while staying within $6.3\%$ to $14.0\%$ of native FlashAttention-2 prefill on $8{:}1$ GQA ($4.9\%$ to $24.3\%$ on $2{:}1$ GQA for $K \ge 4$) at exact $1.000\times$ KV cache (Appendix~\ref{app:triton}).

\section{Benchmark Suite and Mechanistic Audit}
\label{sec:mechanistic}

\begin{table}[t]
\centering
\scriptsize
\setlength{\tabcolsep}{2.2pt}
\begin{tabular}{llrrl}
\toprule
\textbf{Suite} & \textbf{Task} & \textbf{$N$} & \textbf{$K$} & \textbf{Diagnostic Role} \\
\midrule
Reloc.\ (S1) & Twin-distractor reloc. & $1{,}280$ & $2$ & Cross-img collision$^\ddagger$ \\
Corner (S2) & Tie-break \& 4-corner & $880$ & $1$ & Text-patch bias \\
2D Grid (3A) & $4{\times}4$ region readout & $400$ & $1$ & Coarse 2D layout \\
2D Mat.\ (3C) & $6{\times}6$ gridline-free & $400$ & $1$ & Fine 2D $(\Delta r, \Delta c)$ \\
Spatial (3B) & VSR, CV, BLINK-M & $1{,}427$ & $1\text{ to }4$ & Real-world spatial \\
Guard.\ (3D) & AI2D, SciQA, NLVR2 & $1{,}148$ & $1\text{ to }2$ & VQA retention \\
Catalog (S4) & Multi-img retrieval & $480$ & $6\text{ to }24$ & Medium-K bind \\
Real-World & MMStar, Muir, OCR, & $5{,}365$ & $1\text{ to }8$ & Broad VLM transfer \\
(6A to 6E) & RefCOCO, Video QA & & & \& box grounding \\
Extrap.\ (6F) & Catalog extrapolation & $240$ & $32, 48$ & Unseen-$K$ transfer \\
Horizon (S7) & High-res / long-prefix & $480$ & $8\text{ to }128$ & Horizon ($58\text{K}$ tok) \\
\bottomrule
\end{tabular}
\caption{\textbf{Overview of the $12{,}100$-item de-contaminated evaluation suite.} $^\ddagger$In Reloc.\ (4-way choice, $25\%$ random guessing), Image~2 places a twin distractor at Image~1's target quadrant $q_1$: models captured by cross-image phase or ViT feature similarity systematically pick $q_1$, pushing relocated accuracy \emph{below} $25\%$ and raising Twin Excess $P(q_1) - P(q_3) > 0$.}
\label{tab:suites}
\end{table}

\begin{figure*}[t]
  \centering
  \includegraphics[width=\textwidth]{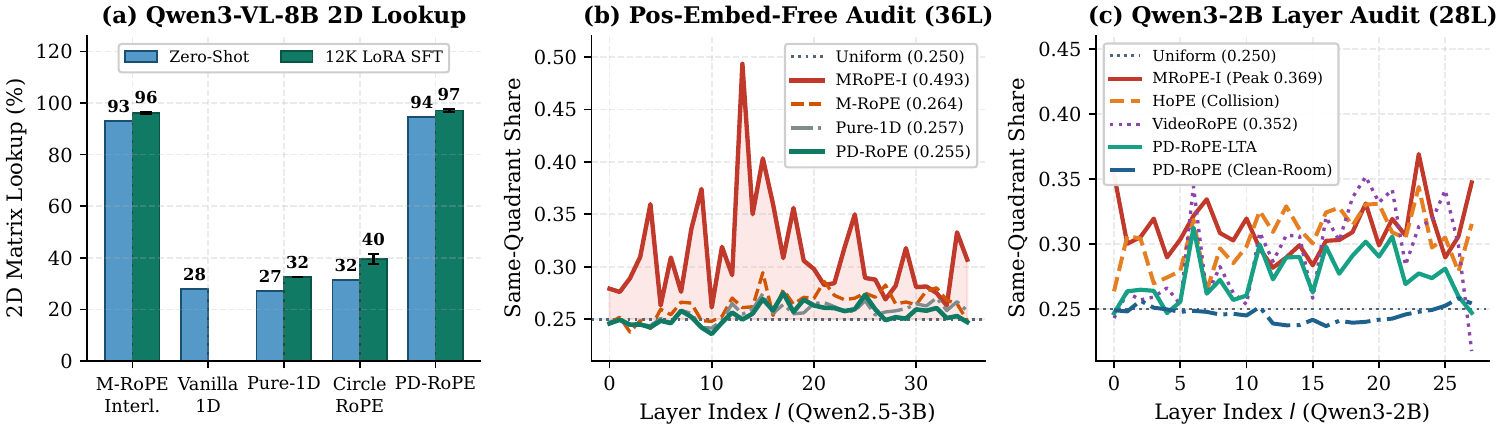}
  \caption{\textbf{2D Locality Preservation and Layer-Wise Cross-Image Attention Audit.} \textbf{(a)} On Qwen3-VL-8B gridline-free $6\times 6$ matrix lookup, single-vector 1D and cone methods (\vanillaoned{}, \pureoned{}, \circlerope{}) drop by $61.5$ to $65.8$~pp zero-shot and fail to recover after $12\text{K}$-sample LoRA SFT, whereas \pdrope{} preserves $94.5\%$ zero-shot and $97.1\%$ post-SFT accuracy. \textbf{(b)} On pos-embed-free Qwen2.5-3B grafts ($36$ layers), conditional Image-1 same-quadrant attention share (uniform $= 0.250$) spikes to $0.493$ under \mropei{}, whereas \pdrope{} flattens the profile to $0.255$. \textbf{(c)} Comparing warm-connector ($0.274$) vs.\ random-connector ($0.246$) grafts isolates residual ViT content-space position features.}
  \label{fig:mechanistic}
\end{figure*}

Table~\ref{tab:suites} summarizes all ten evaluation groups ($12{,}100$ total items). Every training split enforces crop-free filtering and 3-layer perceptual deduplication (exact SHA-1, $32\times 32$ RGB SHA-1, and 64-bit dHash Hamming distance $\le 6$ across images and video frames). Paired significance tests use two-sided $10{,}000$-flip scene-clustered permutation tests with step-down Holm-Bonferroni correction ($p_{\mathrm{Holm}} < 0.05$).

\begin{table}[t]
\centering
\scriptsize
\setlength{\tabcolsep}{1.2pt}
\begin{tabular}{llcccccc}
\toprule
\textbf{Model} & \textbf{Geometry} & \textbf{Reloc.} & \textbf{Twin} & \textbf{SameQ} & \textbf{2D Mat.} & \textbf{BLINK} & \textbf{Guard.} \\
 & & $\uparrow$ & \textbf{Ex.\ $\downarrow$} & \textbf{Attn $\downarrow$} & \textbf{(3C) $\uparrow$} & $\uparrow$ & \textbf{VQA $\uparrow$} \\
\midrule
\multirow{6}{*}{\shortstack[l]{Q3-8B\\Zero-Shot}}
 & \mrope{}-Int. & $16.6$ & $+41.2$ & $25.2$ & $93.0$ & $\mathbf{61.2}$ & $74.0$ \\
 & \hope{} & $21.7^*$ & $\mathbf{+18.7}$ & $27.6$ & $24.3^\dagger$ & $56.8^\dagger$ & $72.1$ \\
 & \pureoned{} & $24.0^*$ & $+33.5$ & $25.3$ & $27.3^\dagger$ & $50.7^\dagger$ & $70.6^\dagger$ \\
 & \circlerope{} & $17.8$ & $+38.2$ & $\mathbf{24.6}$ & $31.5^\dagger$ & $59.9$ & $72.5$ \\
 & \vanillaoned{} & $6.8^\dagger$ & $+69.7$ & $24.9$ & $28.0^\dagger$ & $56.1^\dagger$ & $72.7$ \\
\cmidrule(lr){2-8}
 & \textbf{\pdrope{}} & $18.1$ & $+38.2$ & $25.6$ & $\mathbf{94.5}$ & $59.1$ & $\mathbf{74.1}$ \\
\midrule
\multirow{6}{*}{\shortstack[l]{Q2.5-7B\\Zero-Shot}}
 & \mrope{} (Ref) & $20.8$ & $+32.1$ & $26.2$ & $\mathbf{81.5}$ & $47.8$ & $\mathbf{67.3}$ \\
 & \hope{} & $19.5$ & $+50.0$ & $31.7$ & $70.0^\dagger$ & $47.8$ & $66.0$ \\
 & \pureoned{} & $22.8$ & $+44.3$ & $26.5$ & $74.5^\dagger$ & $46.7$ & $66.1$ \\
 & \circlerope{} & $24.4^*$ & $\mathbf{+27.7}$ & $\mathbf{25.5}$ & $79.5$ & $48.3$ & $\mathbf{67.3}$ \\
 & \vanillaoned{} & $11.1^\dagger$ & $+52.8$ & $25.6$ & $57.8^\dagger$ & $42.1^\dagger$ & $63.9^\dagger$ \\
\cmidrule(lr){2-8}
 & \textbf{\pdrope{}} & $23.8$ & $+41.5$ & $26.6$ & $78.5^\dagger$ & $\mathbf{48.6}$ & $66.4$ \\
\midrule
\multirow{4}{*}{\shortstack[l]{Q3-8B\\LoRA SFT}}
 & \mrope{}-Int.\ & $21.9$ & $+25.7$ & -- & $96.1$ & $\mathbf{60.6}$ & $73.6$ \\
 & \pureoned{} & $19.9$ & $+29.1$ & -- & $32.5$ & $52.8$ & $73.3$ \\
 & \circlerope{} & $23.4$ & $+27.5$ & -- & $39.6$ & $56.6$ & $73.1$ \\
\cmidrule(lr){2-8}
 & \textbf{\pdrope{}} & $22.7$ & $\mathbf{+18.4}$ & -- & $\mathbf{97.1}$ & $58.8$ & $\mathbf{74.0}$ \\
\bottomrule
\end{tabular}
\caption{\textbf{Zero-shot rotary surgery and $12\text{K}$-sample LoRA SFT on pretrained 7B and 8B VLMs (\%).} \texttt{SameQ Attn} denotes layer-averaged conditional Image-1 attention share on the matching quadrant ($25.0\%$ uniform). $^*$ and $^\dagger$ mark zero-shot $p_{\mathrm{Holm}} < 0.05$ gains and drops vs.\ native reference (\texttt{Ref}) across the $10$-arm Phase-1 family; \texttt{Reloc.} ($<25\%$ capture regime) is unbolded.}
\label{tab:mechanistic}
\end{table}

\paragraph{Causal Diagnosis on Pretrained VLMs and Layer Audits.}
Table~\ref{tab:mechanistic} and Figure~\ref{fig:mechanistic} isolate two distinct failure mechanisms:
\begin{enumerate}
  \item \textbf{2D Lookup Collapse Under Global 1D or Reallocated Axes:} On Qwen3-VL-8B, flattening intra-image positions (\vanillaoned{} and \pureoned{}) or projecting onto a cone (\circlerope{}) drops $6\times 6$ gridline-free matrix lookup from $93.0\%$ to $28.0\%^\dagger$, $27.3\%^\dagger$, and $31.5\%^\dagger$ ($p_{\mathrm{Holm}} \le 10^{-3}$), while \vanillaoned{} also drops relocated accuracy to $6.8\%^\dagger$ ($+69.7$~pp Twin Excess); $12{,}000$ LoRA SFT samples recover only $32.5\%$ to $39.6\%$. Zero-shot \hope{} drops to $24.3\%^\dagger$ on Qwen3-VL-8B because replacing 3-way interleaved $[24T, 20H, 20W]$ channels with 2-way high-frequency $(H, W)$ misaligns pretrained spatial heads. Preserving native intra-span axes in \pdrope{} retains $94.5\%$ zero-shot and $97.1\%$ post-LoRA accuracy while cutting Twin Excess from $+25.7$ to $+18.4$~pp.
  \item \textbf{Cross-Image Identity Collisions in \hope{} and \mropei{}:} On Qwen2.5-VL-7B (which retains $70.0\%^\dagger$ zero-shot \texttt{3C} under \hope{}), zeroing $\omega_t = 0$ while resetting $(H, W)$ per image creates an exact $\mathbf{I}_{128}$ cross-image rotary collision: layer-averaged same-quadrant attention share jumps from $26.2\%$ (native) to $31.7\%$ and Twin Excess surges from $+32.1$ to $+50.0$~pp. Holding \hope{}'s channel map and $\omega_t = 0$ fixed while restoring diagonal spatial jumps (\hope{}-Jump) drops same-quadrant share immediately back to $24.8\%$ and Twin Excess to $+33.4$~pp. Across 36-layer pos-embed-free Qwen2.5-3B grafts (Figure~\ref{fig:mechanistic}b), \mropei{} similarly drives same-quadrant attention to $49.3\%$ ($2.0\times$ the $25.0\%$ uniform baseline), whereas pair-decoupling flattens cross-image share to $25.5\%$.
\end{enumerate}

\begin{table*}[t]
\centering
\scriptsize
\setlength{\tabcolsep}{3.0pt}
\begin{tabular}{llcccccccccc}
\toprule
\textbf{Backbone} & \textbf{Geometry} & \textbf{Step/} & \textbf{RW Avg} & \textbf{MMStar} & \textbf{MuirBench} & \textbf{RefCOCO} & \textbf{Video QA} & \textbf{Catalog} & \textbf{Extrap.} & \textbf{2D Grid} & \textbf{2D Mat.} \\
 & & \textbf{Img} & \textbf{(6A to 6E)} & \textbf{(6A)} & \textbf{(6B)} & \textbf{(6D)} & \textbf{(6E)} & \textbf{(S4)} & \textbf{($K{=}32,48$)} & \textbf{(3A)} & \textbf{(3C)$^\S$} \\
\midrule
\multirow{8}{*}{\shortstack[l]{Qwen3-2B-Graft\\(3-Seed Mean$\pm$SD)}}
 & \mropeint{} (Ref) & $+14$ & $47.4\pm 0.4$ & $\mathbf{42.9}$ & $38.2$ & $42.8$ & $59.3$ & $\mathbf{92.7}$ & $84.4$ & $83.3$ & $24.4$ \\
 & \videorope{} & $+14$ & $\mathbf{48.0\pm 1.2}$ & $\mathbf{42.9}$ & $\mathbf{40.1}^*$ & $44.2$ & $58.2$ & $91.8$ & $\mathbf{86.0}$ & $85.2^*$ & $26.9$ \\
 & \vanillaoned{} & $+196$ & $47.7\pm 0.9$ & $41.6$ & $39.2$ & $42.8$ & $\mathbf{59.7}$ & $90.8$ & $77.8^\dagger$ & $\mathbf{97.1}^*$ & $27.3$ \\
 & \hope{} & $0$ ($\omega_t{=}0$) & $46.1\pm 0.5$ & $40.7$ & $37.0$ & $\mathbf{44.8}$ & $56.8$ & $90.5$ & $75.3^\dagger$ & $88.2^*$ & $23.7$ \\
 & \mropei{} & $+1$ & $45.6\pm 0.1^\dagger$ & $41.4$ & $32.0^\dagger$ & $43.5$ & $57.2$ & $52.2^\dagger$ & $37.8^\dagger$ & $79.6^\dagger$ & $24.0$ \\
 & \pureoned{} & $+1$ & $45.6\pm 1.2^\dagger$ & $40.1^\dagger$ & $38.6$ & $41.0$ & $56.9$ & $87.4^\dagger$ & $65.6^\dagger$ & $80.5^\dagger$ & $23.9$ \\
\cmidrule(lr){2-12}
 & \textbf{\pdropelta{}} (0 extra) & $\mathbf{+1}$ & $46.8\pm 0.8$ & $41.2$ & $38.5$ & $43.2$ & $57.3$ & $91.0$ & $77.8^\dagger$ & $92.6^*$ & $24.5$ \\
 & \textbf{\pdropeplus{}} ($+0.56\text{M}$) & $\mathbf{+1}$ & $46.6\pm 0.3$ & $41.6$ & $36.9$ & $43.3$ & $58.1$ & $90.1$ & $75.1^\dagger$ & $87.1^*$ & $22.8$ \\
\midrule
\multirow{4}{*}{\shortstack[l]{Qwen2.5-3B-Graft\\(0 ViT Pos)}}
 & \mrope{} (Ref) & $+16$ & $42.8$ & $40.5$ & $36.4$ & $31.4$ & $55.4$ & $\mathbf{85.0}$ & $\mathbf{66.3}$ & $55.8$ & $26.5$ \\
 & \mropei{} & $+1$ & $42.3$ & $\mathbf{41.5}$ & $32.0^\dagger$ & $31.0$ & $\mathbf{56.2}$ & $42.1^\dagger$ & $33.3^\dagger$ & $\mathbf{67.5}$ & $26.0$ \\
 & \pureoned{} & $+1$ & $42.0$ & $40.6$ & $35.3$ & $30.6$ & $55.8$ & $74.4^\dagger$ & $57.9^\dagger$ & $51.8$ & $25.5$ \\
\cmidrule(lr){2-12}
 & \textbf{\pdrope{}} & $\mathbf{+1}$ & $\mathbf{43.2}$ & $40.6$ & $\mathbf{37.9}$ & $\mathbf{31.9}$ & $\mathbf{56.2}$ & $82.5$ & $58.3^\dagger$ & $62.3$ & $25.0$ \\
\bottomrule
\end{tabular}
\caption{\textbf{Neutral-ground pure-text LLM adaptation ($51{,}200$ samples, $800$ steps, evaluated at $448\times 448$ within the base LLM's $40{,}960$ position window).} \texttt{Step/Img} reports rotary cursor growth per $14\times 14$ ($16\times 16$) merged image. $^*$ and $^\dagger$ mark $p_{\mathrm{Holm}} < 0.05$ wins and losses vs.\ native \texttt{Ref}. $^\S$Without million-sample OCR pretraining, gridline-free $6\times 6$ character matrix lookup (\texttt{3C}) stays at the $25\%$ 4-way chance floor across all grafted geometries, whereas $4\times 4$ region readout (\texttt{3A}) is learned. Secondary ablations appear in Appendix~\ref{app:ablations}.}
\label{tab:graft}
\end{table*}

\section{Neutral-Ground Grafting and Binding Horizon}
\label{sec:experiments}

To remove $>1\text{T}$-token native \mrope{} pretraining priors \cite{wei2025videorope,huang2026mropei}, we graft frozen ViT encoders onto \textbf{pure-text LLMs that have never seen visual tokens or 3D RoPE}: (1) \textbf{Qwen3-2B-Graft} (frozen Qwen3-VL-2B SigLIP2 ViT + connector onto pure-text Qwen3-1.7B \cite{yang2025qwen3}, $28$ layers, $\theta = 10^6$, trained for $800$ steps on $51{,}200$ 5-bucket multimodal samples across 3 seeds), and (2) \textbf{Qwen2.5-3B-Graft} (frozen pos-embed-free Qwen2.5-VL-3B windowed ViT onto pure-text Qwen2.5-3B, $36$ layers).

\begin{figure*}[t]
  \centering
  \includegraphics[width=0.96\textwidth]{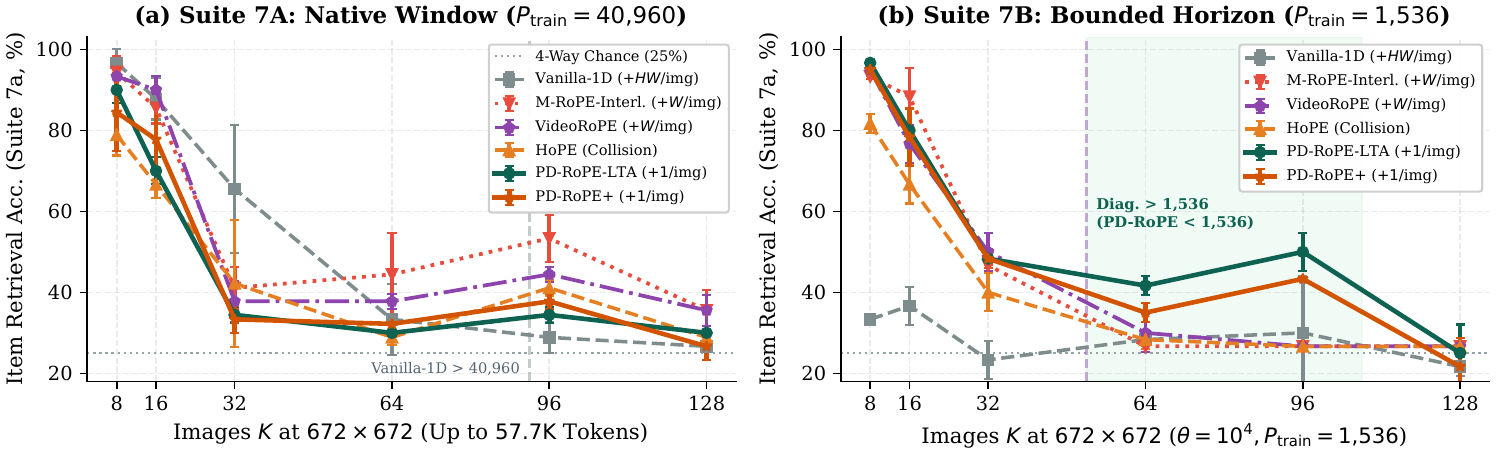}
  \caption{\textbf{Binding Position-Horizon Evaluation on High-Resolution Multi-Image Retrieval (Suite 7a, $K \in \{8, \dots, 128\}$ images at $672\times 672$, up to $57{,}700$ tokens).} \textbf{(a)} On native-window Qwen3-2B grafts ($P_{\mathrm{train}} = 40{,}960$, $\theta = 10^6$, 3 seeds), \vanillaoned{} crosses $P_{\mathrm{train}}$ between $K=64$ ($28{,}899$) and $K=96$ ($43{,}299$) and drops to the $25\%$ chance floor, while diagonal-stride \mropeint{} and \videorope{} stay at $\le 3{,}939 \ll P_{\mathrm{train}}$. \textbf{(b)} Under a controlled bounded horizon ($P_{\mathrm{train}} = 1{,}536$, $\theta = 10{,}000$, 2 seeds), \vanillaoned{} overflows at $K=8$ ($3{,}698$), \mropeint{} and \videorope{} drop to chance once positions cross $1{,}536$ at $K \in \{64, 96\}$, and \hope{} degrades from $\mathbf{I}_{128}$ collisions, whereas unscaled \pdropelta{} and \pdropeplus{} stay inside $P_{\mathrm{train}}$ ($\le 1{,}379$) and sustain $41.7\%$ to $50.0\%$ retrieval at $K \in \{64, 96\}$.}
  \label{fig:horizon}
\end{figure*}

\subsection{Short-Horizon Parity and Baseline Diagnosis}
Table~\ref{tab:graft} reveals three clear patterns inside the base LLM's native position window ($L \le 8{,}436 < 40{,}960$):
\begin{enumerate}
  \item \textbf{Parity With \videorope{} and \mropeint{} at $14\times$ Compression:} Across 3 seeds on real-world benchmarks (\texttt{RW Avg}), \pdropelta{} ($46.8\pm 0.8\%$) and \pdropeplus{} ($46.6\pm 0.3\%$; $47.3\pm 0.8\%$ unshifted in Appendix~\ref{app:ablations}) show no significant difference against \mropeint{} ($47.4\pm 0.4\%$) while compressing cursor growth from $+14$ to $+1$ per image and lifting $4\times 4$ \texttt{2D Grid} readout to $92.6\%^*$ and $87.1\%^*$ ($+9.3$ and $+3.8$~pp over \texttt{Ref}). On synthetic $K \in \{32, 48\}$ extrapolation \emph{inside} the $40{,}960$ window (\texttt{Extrap.}), \videorope{} ($86.0\%$) and \mropeint{} ($84.4\%$) lead \pdropelta{} ($77.8\%^\dagger$) because warm grafting inherits a $100.7\text{M}$-parameter connector pretrained under $\Delta s = \max(H, W) = 14$ strides. Re-initializing all $100.7\text{M}$ connector weights from scratch for $3{,}000$ steps ($192\text{K}$ samples; Appendix~\ref{app:ablations}) removes this gap on learned real-world suites (\pdropeplus{} $27.4\%$ vs.\ \videorope{} $27.2\%$ and \mropeint{} $27.1\%$, $p = 0.785$), though $192\text{K}$ samples leave synthetic $K \ge 32$ and dense OCR at the $25\%$ chance floor across all methods.
  \item \textbf{Why \vanillaoned{} Performs Well at Short Horizons Yet Fails Geometrically:} Sequential 1D indexing (\vanillaoned{}) reaches $47.7\pm 0.9\%$ \texttt{RW Avg} and $97.1\%^*$ on \texttt{2D Grid} (\texttt{3A}) on Qwen3-2B-Graft because SigLIP2's learned 2D ViT position embeddings encode coarse spatial layout into token features and raster distances $14\Delta r + \Delta c$ preserve row adjacency. On pos-embed-free Qwen2.5-3B-Graft (zero ViT absolute position embeddings), preserving intra-image 2D offsets in \mropei{} ($67.5\%$) and \pdrope{} ($62.3\%$) lifts single-image \texttt{3A} above \pureoned{} ($51.8\%$) and \mrope{} ($55.8\%$), while \pdrope{} avoids \mropei{}'s $40.4$~pp Catalog collapse. Crucially, \vanillaoned{} consumes $+196$ to $+441$ rotary positions per image, overflowing early in Section~\ref{sec:horizon}.
  \item \textbf{Multi-Image Bottleneck of Spatial-Reset Baselines:} Resetting $(H, W)$ per image drops \mropei{} by $38.9$~pp on Catalog ($52.2\%^\dagger$ vs.\ $91.0\%$ \pdropelta{}, $p = 10^{-4}$), $40.0$~pp on $K \in \{32, 48\}$ extrapolation ($37.8\%^\dagger$ vs.\ $77.8\%$), and $6.2$~pp on MuirBench vs.\ \texttt{Ref} ($p_{\mathrm{Holm}} = 9\times 10^{-4}$). Similarly, \hope{} trails at $46.1\pm 0.5\%$ \texttt{RW Avg} and $75.3\%^\dagger$ on unseen-$K$ extrapolation, whereas restoring diagonal jumps in counterfactual \hope{}-Jump rebounds to $95.2\%$ on Catalog and $86.7\%$ on $K \in \{32, 48\}$ extrapolation.
\end{enumerate}

\subsection{When the Position Horizon Binds (Suite 7)}
\label{sec:horizon}

\begin{table}[t]
\centering
\scriptsize
\setlength{\tabcolsep}{1.3pt}
\begin{tabular}{llcccccc}
\toprule
\textbf{Regime} & \textbf{Geometry} & \textbf{Max} & \textbf{$K{=}8$} & \textbf{$K{=}32$} & \textbf{$K{=}64$} & \textbf{$K{=}96$} & \textbf{$K{=}128$} \\
 & & \textbf{Pos} & & & & & \\
\midrule
\multirow{6}{*}{\shortstack[l]{Nat.\ $40.9\text{K}$\\($\theta{=}10^6$, 3s)}}
 & \vanillaoned{} & $57{,}699$ & $\mathbf{96.7}$ & $\mathbf{65.6}^*$ & $33.3$ & $28.9^\dagger$ & $26.7$ \\
 & \mrope{}-Int.\ & $3{,}939$ & $94.4$ & $41.1$ & $\mathbf{44.4}$ & $\mathbf{53.3}$ & $\mathbf{35.6}$ \\
 & \videorope{} & $3{,}939$ & $93.3$ & $37.8$ & $37.8$ & $44.4$ & $\mathbf{35.6}$ \\
 & \hope{} & $1{,}379$ & $78.9$ & $42.2$ & $28.9$ & $41.1$ & $28.9$ \\
 & \textbf{\pdropelta{}} & $\mathbf{1{,}379}$ & $90.0$ & $34.4$ & $30.0$ & $34.4^\dagger$ & $30.0$ \\
 & \textbf{\pdropeplus{}} & $\mathbf{1{,}379}$ & $84.4$ & $33.3$ & $32.2$ & $37.8^\dagger$ & $26.7$ \\
\midrule
\multirow{6}{*}{\shortstack[l]{Bnd.\ $1{,}536$\\($\theta{=}10^4$, 2s)}}
 & \vanillaoned{} & $57{,}699$ & $33.3^\dagger$ & $23.3$ & $28.3$ & $30.0$ & $21.7$ \\
 & \mrope{}-Int.\ & $3{,}939$ & $93.3$ & $46.7$ & $26.7$ & $26.7$ & $26.7$ \\
 & \videorope{} & $3{,}939$ & $95.0$ & $\mathbf{50.0}$ & $30.0$ & $26.7$ & $26.7$ \\
 & \hope{} & $1{,}379$ & $81.7$ & $40.0$ & $28.3$ & $26.7$ & $26.7$ \\
 & \textbf{\pdropelta{}} & $\mathbf{1{,}379}$ & $\mathbf{96.7}$ & $48.3$ & $\mathbf{41.7}$ & $\mathbf{50.0}$ & $25.0$ \\
 & \textbf{\pdropeplus{}} & $\mathbf{1{,}379}$ & $95.0$ & $48.3$ & $35.0$ & $43.3$ & $21.7$ \\
\cmidrule(lr){1-8}
\multirow{2}{*}{\shortstack[l]{+YaRN\\($s{=}4$, 2s)}}
 & \videorope{} & $3{,}939$ & $\mathbf{95.0}$ & $\mathbf{61.7}$ & $43.3$ & $\mathbf{53.3}$ & $\mathbf{43.3}$ \\
 & \textbf{\pdropelta{}} & $\mathbf{1{,}379}$ & $\mathbf{95.0}$ & $58.3$ & $\mathbf{58.3}$ & $38.3$ & $36.7$ \\
\bottomrule
\end{tabular}
\caption{\textbf{High-Resolution Position-Horizon Retrieval (Suite 7a, $672\times 672$ tiles, $441$ visual tokens/image, $N=180$).} Multi-seed accuracy (\%) across $K$ images ($25.0\%$ 4-way chance floor). $^*$ and $^\dagger$ mark $p_{\mathrm{Holm}} < 0.05$ wins and losses vs.\ \mrope{}-Int.\ (\texttt{Ref}) within each unscaled regime; chance-floor columns ($<30\%$) are unbolded.}
\label{tab:horizon}
\end{table}

In all standard benchmarks above, prompt lengths stay below $8{,}500$ tokens, never testing Property~(iii) of Proposition~\ref{prop:trilemma}. Suite~7 ($K \in \{8, 16, 32, 64, 96, 128\}$ at $672\times 672$, $21\times 21 = 441$ visual tokens per image, up to $57{,}700$ tokens) evaluates high-resolution multi-image retrieval where the trained rotary horizon binds (Figure~\ref{fig:horizon}, Table~\ref{tab:horizon}; Appendix~\ref{app:ablations}):
\begin{enumerate}
  \item \textbf{Native $40{,}960$ Window and $80\text{K}$-Token Dilution (Suite 7A):} On Qwen3-1.7B's native window ($P_{\mathrm{train}} = 40{,}960$, $\theta = 10^6$), \vanillaoned{} advances by $+441$ positions per image: it leads inside $P_{\mathrm{train}}$ ($96.7\%$ at $K=8$, $65.6\%^*$ at $K=32$), then crosses $40{,}960$ at $K=96$ ($43{,}299$) and drops to the chance floor ($28.9\%^\dagger$ at $K=96$, rebounding to $42.2\%$ under inference-time YaRN $s=2$; $26.7\%$ at $K=128$). Diagonal-stride \mropeint{} and \videorope{} reach only $3{,}939 \ll 40{,}960$ at $K=128$, never overflowing $40{,}960$ via images alone ($53.3\%$ and $44.4\%$ at $K=96$, ahead of \pdropelta{} $34.4\%^\dagger$ and \pdropeplus{} $37.8\%^\dagger$ due to the inherited $+14$ connector prior), while prepending $37.5\text{K}$ prefix tokens ($80{,}756$ total tokens at $K=96$) hits softmax attention dilution across all $L_{\mathrm{train}} \le 2{,}048$ grafts ($26.7\%$ to $32.2\%$).
  \item \textbf{Controlled Bounded Horizon ($P_{\mathrm{train}} = 1{,}536$, $\theta = 10{,}000$, Suite 7B):} Training all six core geometries under a bounded $1{,}536$-position horizon isolates rotary extrapolation from $80\text{K}$-token dilution: \vanillaoned{} overflows at $K=8$ ($3{,}698 > 1{,}536$, $33.3\%^\dagger$), \mropeint{} and \videorope{} match \pdropelta{} at $K \le 32$ ($1{,}059 < 1{,}536$) before crossing $1{,}536$ at $K \in \{64, 96\}$ ($2{,}019$ to $2{,}979$) and falling to $26.7\%$ to $30.0\%$, and \hope{} drops to $26.7\%$ to $28.3\%$ from $\mathbf{I}_{128}$ cross-image collisions. Unscaled \pdropelta{} and \pdropeplus{} stay inside $P_{\mathrm{train}}$ ($739$ to $1{,}059$) and sustain $41.7\%$ / $35.0\%$ at $K=64$ and $50.0\%$ / $43.3\%$ at $K=96$ (pooled $K \in \{64, 96\}$ \pdropelta{} gain: $+19.2\text{ pp}^*$ over \mropeint{}, $p_{\mathrm{Holm}} = 0.044$, and $+17.5$~pp over \videorope{}, $p = 0.015$), before reaching softmax dilution at $K=128$ ($57{,}700$ tokens). Inference-time YaRN ($s = 4.0$, frequency interpolation plus $1.14\times$ temperature scaling \cite{peng2024yarn}) rescues \videorope{}+YaRN ($43.3\%$ to $53.3\%$ across $K=64$ to $128$) and lifts \pdropelta{}+YaRN to $58.3\%$ at $K=64$.
\end{enumerate}

\section{Limitations and Conclusion}
\label{sec:conclusion}

\paragraph{Practitioner Guide and Limitations.}
When fine-tuning an existing VLM with a small SFT budget ($\le 50\text{K}$ samples) entirely within its pretrained position window, \videorope{} or native \mropeint{} aligns directly with the inherited $\max(H, W)$ connector stride prior. When training connectors from scratch, serving long multi-image or interleaved document streams where rotary horizon compression binds, or requiring collision-free multi-image grounding at $1.000\times$ KV cache, \pdropelta{} (zero extra parameters) and \pdropeplus{} provide a clean drop-in upgrade. Two systems limitations remain: first, at $K=32$ on $2{:}1$ GQA, training step latency is $1.29\times$ (\texttt{FlexAttention}) to $1.65\times$ (\texttt{Triton}) of FlashAttention-2 ($6.1\%$ to $13.8\%$ on $8{:}1$ GQA), motivating a custom SM90 WGMMA CUTLASS kernel \cite{shah2024flashattention3}; second, Observation~\ref{obs:kv_exact} assumes atomic span prefill, so chunked prefill across mid-image boundaries must buffer $\mathbf{K}_{\mathrm{intra}}$ transiently until span completion.

\paragraph{Conclusion.}
Assigning a single static rotary coordinate per token forces an unnecessary conflict between intra-image 2D perception, cross-image collision-freeness, and compact sequence horizons. Lifting multimodal RoPE to a span-scoped per-pair operator resolves both cross-image phase collisions and 2D lookup collapse while preserving $1.000\times$ KV-cache efficiency and extending effective multi-image context horizons by an order of magnitude.

\bibliography{references}

\clearpage
\appendix

\section{Complete Mathematical Proofs}
\label{app:proofs}

\subsection{Full Proof of Proposition~\ref{prop:trilemma} and Text-to-Patch Asymmetry}
Let $\mathbf{p}_{m,r,c} = (T_{m,r,c}, H_{m,r,c}, W_{m,r,c}) \in \Z_{\ge 0}^3$ denote the integer coordinate assigned to patch $(r, c) \in \{0, \dots, H-1\} \times \{0, \dots, W-1\}$ of image $S_m$ ($H, W \ge 2$). Under Property~(i), $T_{m,r,c} = T_{m,0,0}$, $H_{m,r,c} = H_{m,0,0} + \alpha r$, and $W_{m,r,c} = W_{m,0,0} + \beta c$ with $\alpha, \beta \in \Z \setminus \{0\}$.

\paragraph{Text-to-Patch Distance Asymmetry ($K \ge 1$).}
For any text token $t \notin S_m$ at isotropic coordinate $\mathbf{p}_t = (s_t, s_t, s_t)$, $\mathbf{p}_t - \mathbf{p}_{m,r,c} = (s_t - T_{m,0,0},\, s_t - H_{m,0,0} - \alpha r,\, s_t - W_{m,0,0} - \beta c)$ assumes $H \ge 2$ distinct vertical offsets across $r$ and $W \ge 2$ distinct horizontal offsets across $c$, creating systematic corner distance bias (empirically $+14.12$ nats on Qwen3-VL-8B in Suite~2A).

\paragraph{General and Stride-Aligned Horizon Lower Bounds ($K \ge 2$).}
Within each image $S_m$, $(\alpha r_1, \beta c_1) \neq (\alpha r_2, \beta c_2)$ for $(r_1, c_1) \neq (r_2, c_2)$. Across distinct images $m \neq n$, Property~(ii) forbids $(H_{m,r_1,c_1}, W_{m,r_1,c_1}) = (H_{n,r_2,c_2}, W_{n,r_2,c_2})$. Hence all $K H W$ patches occupy $K H W$ distinct integer points in $\{0, \dots, s_{\mathrm{text}} - 1\}^2$ by causal monotonicity $s_{\mathrm{text}} > \max_{m,r,c}\max(T_{m,r,c}, H_{m,r,c}, W_{m,r,c}) \ge 0$. Thus $s_{\mathrm{text}}^2 \ge K H W \implies s_{\mathrm{text}} \ge \lceil\sqrt{K H W}\rceil$. Under coordinatewise non-decreasing stride-aligned origins ($H_{m+1,0,0} \ge H_{m,0,0}$, $W_{m+1,0,0} \ge W_{m,0,0}$, $\alpha, \beta \ge 1$, $\alpha \mid H_{m,0,0}$, $\beta \mid W_{m,0,0}$), each of the $K-1$ transitions must advance $H_{0,0}$ by at least $\alpha H$ or $W_{0,0}$ by at least $\beta W$ to avoid colliding at $r_1 = \Delta H_0/\alpha, c_1 = \Delta W_0/\beta$, yielding $s_{\mathrm{text}} \ge \lceil(K-1)/2\rceil\min(\alpha H, \beta W) + \min(\alpha(H-1), \beta(W-1)) + 1 = \Omega(K\min(H, W) + \max(H, W))$, and $s_{\mathrm{text}} \ge K\max(H, W)$ for unit-stride diagonal jumps ($\alpha = \beta = 1$). \qed

\subsection{Proof of Observation~\ref{obs:kv_exact} and \pdropelta{} Spectral Collapse}
Under atomic span prefill, cached visual tokens $j < L_{\mathrm{past}}$ satisfy $\mathrm{span}(j) \le M_{\mathrm{past}}$. Any later text decode token satisfies $\mathrm{span}(q) = 0$, and any new visual span in a subsequent turn receives $\mathrm{span}(i) \ge M_{\mathrm{past}} + 1 > \mathrm{span}(j)$. Thus $\mathrm{span}(i) = \mathrm{span}(j) \ge 1$ is identically false for all $i \ge L_{\mathrm{past}}, j < L_{\mathrm{past}}$, so $S_{i,j}$ reads only $\mathbf{K}_{\mathrm{cross}}[j]$. Moreover, under~\eqref{eq:pcross}, $\mathbf{p}^{\mathrm{cross}}_i = (u_i, u_i, u_i)$ gives $\phi_k(\mathbf{p}^{\mathrm{cross}}_i) - \phi_k(\mathbf{p}^{\mathrm{cross}}_j) = (u_i - u_j)\omega_k$ for every rotary pair $k \in \{0, \dots, d-1\}$ regardless of how $\mathcal{I}_T \sqcup \mathcal{I}_H \sqcup \mathcal{I}_W$ is partitioned, whereas \hope{} sets $\omega_k = 0$ for $k \in \mathcal{I}_T$ and $\Delta H = \Delta W = 0$ at matching patch coordinates across images, yielding $\Delta \phi_k = 0$ for all $k \in \{0, \dots, d-1\}$. \qed

\section{Fused Triton Kernel and FlexAttention Comparison}
\label{app:triton}

\begin{figure*}[t]
  \centering
  \includegraphics[width=\textwidth]{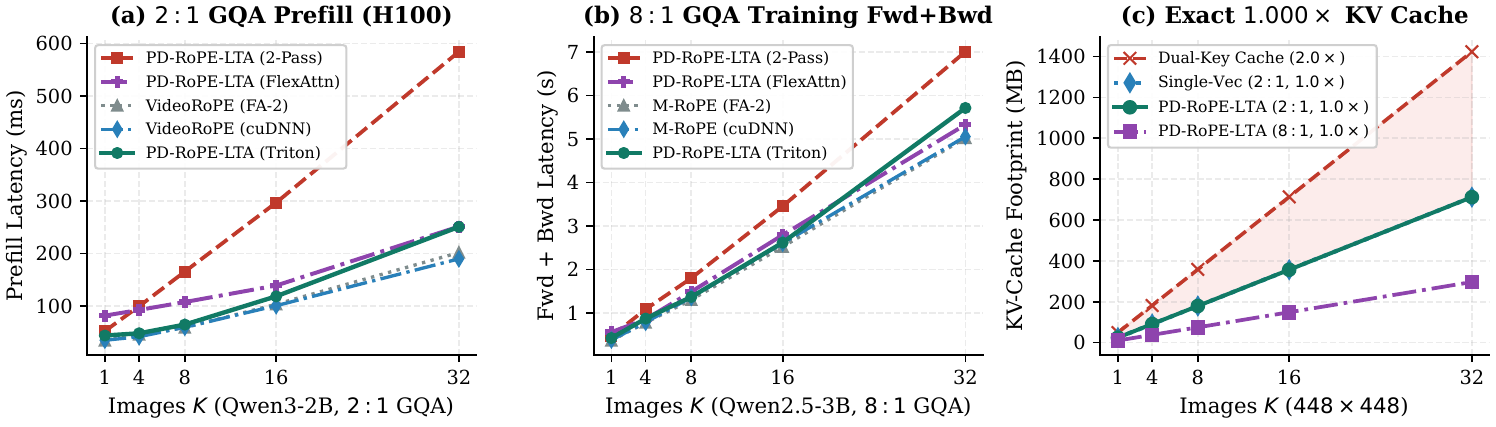}
  \caption{\textbf{NVIDIA H100 80GB SM90 Systems Benchmark ($K \in \{1, 4, 8, 16, 32\}$ images at $448\times 448$).} Prefill latency, training forward+backward latency, decode throughput, and $1.000\times$ KV-cache HBM across $2{:}1$ GQA (Qwen3-2B) and $8{:}1$ GQA (Qwen2.5-3B).}
  \label{fig:systems_app}
\end{figure*}

\paragraph{Why Single-Pass \texttt{FlexAttention} \texttt{score\_mod} Cannot Express \pdrope{}.}
In PyTorch \texttt{FlexAttention} \cite{dong2024flexattention}, \texttt{score\_mod(score, b, h, q\_idx, kv\_idx)} transforms the scalar dot product $s = \langle \tilde{\mathbf{q}}_i, \tilde{\mathbf{k}}_j \rangle$ \emph{after} a single matrix multiplication at head dimension $D$. Across $K$ visual spans of size $N_m \ge 2$, the logit matrix~\eqref{eq:pd_logit} equals $\mathbf{S}_{\mathrm{cross}} + \mathbf{M} \odot (\mathbf{S}_{\mathrm{intra}} - \mathbf{S}_{\mathrm{cross}})$, where $\mathbf{M}_{ij} = \mathbb{I}[\mathrm{span}(i) = \mathrm{span}(j) \ge 1]$ is block-diagonal with $K$ independent blocks and therefore has rank $K$. Realizing~\eqref{eq:pd_logit} as a single standard inner product for general queries and keys requires concatenating $(\mathbf{q}^{\mathrm{cross}}, \mathbf{q}^{\mathrm{intra}})$ across span-gated subspaces or doubling the effective dot-product width to $2D$ with a post-dot mask, which violates fixed head dimension $D$ in standard Tensor Core kernels. Expressing exact \pdrope{} in \texttt{FlexAttention} therefore requires two complementary block-sparse passes (\texttt{block\_mask\_cr} and \texttt{block\_mask\_in}) merged via $\mathrm{LSE}$. Figure~\ref{fig:systems_app} summarizes end-to-end H100 latency and KV-cache scaling.

\section{Extended Ablations and Clean-Room Controls}
\label{app:ablations}

\begin{figure*}[t]
  \centering
  \includegraphics[width=\textwidth]{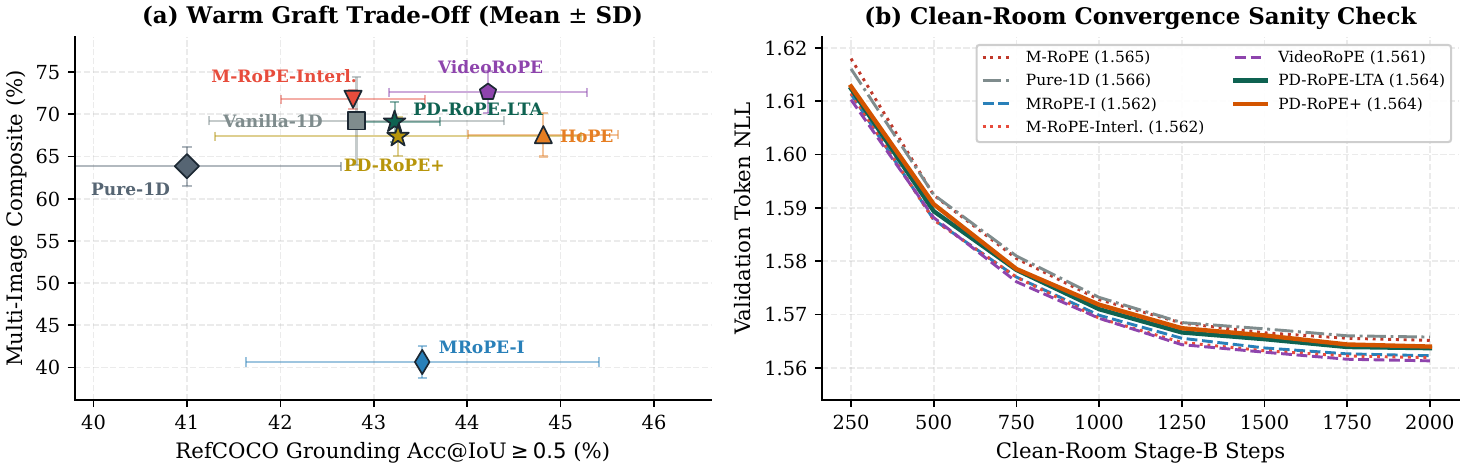}
  \caption{\textbf{Neutral-Ground Multi-Image vs.\ Grounding Frontier and Clean-Room Convergence.} \textbf{(a)} Warm-grafted Qwen3-2B accuracy across multi-image retrieval and RefCOCO grounding. \textbf{(b)} Clean-room random-connector validation NLL across $2{,}000$ Stage-B steps.}
  \label{fig:cleanroom_app}
\end{figure*}

Figure~\ref{fig:cleanroom_app} displays the multi-image vs.\ RefCOCO Pareto frontier across all grafted geometries alongside held-out validation token NLL across $2{,}000$ Stage-B steps when all $100.7\text{M}$ connector parameters are randomly re-initialized from scratch. All $8$ clean-room geometries converge tightly within $0.0048$ NLL ($1.5613$ to $1.5661$), with \pdropeplus{} ($27.37\%$), \videorope{} ($27.16\%$), and \mropeint{} ($27.14\%$) tied on learned real-world benchmarks (\texttt{6A} to \texttt{6E}, $p = 0.785$). Among secondary warm-graft ablations on Qwen3-2B-Graft, native-channel \pdrope{} reaches $46.8\pm 0.5\%$ \texttt{RW Avg}, $91.4\%$ \texttt{Catalog S4}, $78.8\%$ \texttt{Extrap.}, and $95.9\%^*$ \texttt{2D Grid}; unshifted \pdropeplus{} reaches $47.3\pm 0.8\%$ \texttt{RW Avg} ($44.0\%$ RefCOCO, $89.0\%$ \texttt{Catalog S4}, $74.6\%$ \texttt{Extrap.}); counterfactual \hope{}-Jump (2 seeds) rebounds from $46.1\%$ to $47.6\%$ \texttt{RW Avg}, $95.2\%$ \texttt{Catalog S4}, and $86.7\%$ \texttt{Extrap.}; and single-seed contiguous \mrope{} ($46.6\%$ \texttt{RW Avg}, $75.4\%$ \texttt{Extrap.}), \circlerope{} ($46.7\%$, $86.2\%$), and V2PE ($46.0\%$, $64.6\%$) confirm the trade-off across single-vector baselines. Across all $N=480$ Suite~7 items (combining \texttt{7a} catalog retrieval, \texttt{7b} 2-hop key match, and \texttt{7c} $6\times 6$ character lookup), Bounded $P_{\mathrm{train}}=1{,}536$ unscaled accuracy averages $36.8\%$ for \pdropelta{} ($56.9\pm 2.0\%$ on \texttt{7a}) and $36.4\%$ for \pdropeplus{} ($53.6\pm 2.7\%$ on \texttt{7a}) vs.\ $26.4\%$ for \vanillaoned{} ($28.9\pm 3.1\%$ on \texttt{7a}), $33.6\%$ for \hope{} ($45.0\pm 1.6\%$ on \texttt{7a}), and $36.6\%$ to $36.8\%$ for \mropeint{} and \videorope{} ($51.4\%$ and $50.8\%$ on \texttt{7a}).

\end{document}